\documentclass[11pt]{article}

\usepackage[final]{acl}

\usepackage{times}
\usepackage{latexsym}
\usepackage{amsmath}
\usepackage[T1]{fontenc}

\usepackage[utf8]{inputenc}

\usepackage{microtype}

\usepackage{inconsolata}
\usepackage{comment}

\usepackage{graphicx}

\usepackage{booktabs}
\usepackage{tabularx}
\usepackage{xspace}
\usepackage{placeins} 
\usepackage{graphicx}
\usepackage{transparent}
\graphicspath{{svg-inkscape/}}
\providecommand{\svgwidth}{}
\newcommand{\simple}{SIMPLE\xspace}

\usepackage{amssymb}
\usepackage{pifont}
\newcommand{\cmark}{\ding{51}}%
\newcommand{\xmark}{\ding{55}}%

\title{Rethinking Text Simplification Evaluation as Preference Learning}

\author{
  \textbf{Michele Papucci\textsuperscript{1,2}},
  \textbf{Giulia Venturi\textsuperscript{1}},
  \textbf{Felice Dell'Orletta\textsuperscript{1}}
\\
\\
  \textsuperscript{1}ItaliaNLP Lab, Istituto di Linguistica Computazionale “Antonio Zampolli” (CNR-ILC),\\
  \textsuperscript{2}Università di Pisa
\\
    \{name.surname\}@ilc.cnr.it
}

\begin{document}
 \maketitle
\begin{abstract}
Learned evaluation metrics have recently become a promising direction for Text Simplification, yet they formulate evaluation as the prediction of absolute targets, such as human quality ratings, reading levels, or edit quality. We instead formulate simplification evaluation as a preference learning problem and introduce the SIMPLE Score (SImplicity Metric via Preference LEarning), a reference-free learned metric that jointly predicts an interpretable quality score and its uncertainty. Experiments across multiple evaluation benchmarks show that SIMPLE consistently outperforms previous metrics, achieving the strongest agreement with human judgments, better capturing human perceptions of simplicity, and generalizing to out-of-domain scenarios.
\end{abstract}

\section{Introduction}

Text Simplification (TS) aims at rewriting a text so that it becomes easier to read while preserving its original meaning and grammaticality \citep{article}. Recent advances in neural language models \citep{alva-manchego-etal-2020-data}, and more recently in Controllable Text Generation, have substantially improved the ability of automatic systems to generate fluent simplifications while controlling their target complexity level \citep{martin-etal-2020-controllable, papucci-etal-2026-controllable}. As simplification systems have become increasingly effective, automatically evaluating simplification quality in a way that faithfully reflects human judgments has emerged as a major challenge \citep{10.1162/coli_a_00418}. 

\begin{figure}[t]
  \centering
  \includegraphics[width=\columnwidth]{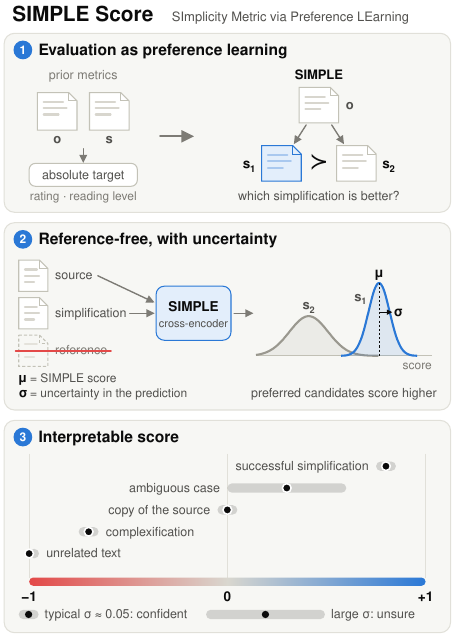}
  \caption{The \simple Score is a reference-free learned metric for Text simplification. It has a clear and interpretable scale and provides a measure of its own uncertainty, telling you when to trust it. \simple highly correlates with both human judgments and human pairwise ranking of candidate simplifications, capturing precisely human perception of simplicity.}
  \label{fig:graphical-abstract}
\end{figure}

Over the years, a wide range of automatic evaluation metrics has been proposed, broadly falling into two families, i.e., reference-based and reference-free metrics, depending on whether they compare the candidate simplification against a human-authored reference \citep{10.3389/frai.2023.1223924}. More recently, learned evaluation metrics have emerged as an alternative to hand-crafted evaluation functions. Rather than explicitly encoding what constitutes a good simplification, these approaches learn simplicity quality directly from training data. Existing learned metrics, however, formulate evaluation as the prediction of an absolute target, such as human quality ratings \citep{maddela-etal-2023-lens}, sentence reading levels \citep{cripwell-etal-2023-simplicity}, or edit quality \citep{heineman-etal-2023-dancing}. 

In this paper, we propose to formulate simplification evaluation as a preference learning problem rather than as the prediction of an absolute target. 
Based on this formulation, we introduce the SIMPLE Score (SImplicity Metric via Preference LEarning), a reference-free learned evaluation metric that combines probabilistic preference learning with regression calibration. Given a complex sentence $o$ and its simplification $s$, \simple learns a preference score that judges the quality of the simplification, maps it onto a quality scale ranging from -1 (unsuccessful simplifications) to +1 (highly successful), and associates each prediction with a confidence estimate, supporting real-world simplification workflows by identifying likely unsuccessful simplifications that warrant human revision. We release the \simple Score as a Python Package and on Hugging Face Spaces to use with Hugging Face's \texttt{evaluate} package\footnote{Resources:\\Github: \url{https://github.com/michelepapucci/simple-score}\\Hugging Face Space: \url{https://huggingface.co/spaces/mpapucci/simple-score}\\PyPi: \url{https://pypi.org/project/simple-score/}\\Simple-Large model: \url{https://huggingface.co/mpapucci/simple-score-large} \\Simple-Base model: \url{https://huggingface.co/mpapucci/simple-score-base} \\Simple-Small model: \url{https://huggingface.co/mpapucci/simple-score-small} }.

\section{Related Work}\label{sec:relwork}

Over the years, a large number of automatic evaluation metrics have been proposed for TS. A recent survey by \citet{10.3389/frai.2023.1223924} provides an overview of existing approaches, which can be broadly characterized along the following dimensions: \textit{i)} whether they rely on human-authored reference simplifications; 
\textit{ii)} the aspect of simplification quality they are designed to capture, such as lexical overlap, e.g., BLEU \citep{papineni-etal-2002-bleu}, edit operations, e.g., SARI \citep{xu-etal-2016-optimizing}, semantic preservation, e.g., MeaningBERT \citep{10.3389/frai.2023.1223924}; 
and \textit{iii)} how the evaluation function is obtained, namely through manually designed scoring functions or by learning from data. Among the most recent learned metrics, training objectives also vary, ranging from explicit human quality ratings, e.g., LENS \citep{maddela-etal-2023-lens}, to sentence reading levels, e.g., SLE \citep{cripwell-etal-2023-simplicity}. 
In addition to learned evaluation metrics for TS, our work lies at the intersection of two further research directions: predictive uncertainty estimation and pairwise preference learning. 

Predictive uncertainty is commonly estimated through heteroscedastic regression, where a network predicts both the conditional mean and variance of a target under a Gaussian likelihood \citep{nix1994estimating}; \citet{kendall2017uncertainties} cast this as capturing \emph{aleatoric} (data) rather than \emph{epistemic} (model) uncertainty, while \citet{lakshminarayanan2017simple} showed that deep ensembles yield well-calibrated uncertainty at scale.

Pairwise preference learning originates in Thurstone's law of comparative judgment \citep{thurstone1927law}, which models the probability of preferring one stimulus over another from their latent scale values and uncertainties, and underpins the reward models used in reinforcement learning from human feedback \citep{lambert2025reinforcement}. Closest to us, \citet{sun2025probabilistic} pair a Bradley--Terry (BT, \citet{bradley-terry}) objective with a learned variance head, yielding reward models with well-calibrated confidence estimates. \simple builds on these ideas but trains jointly on pairwise preferences \emph{and} pointwise human judgements, learning the simplification quality score and its own predictive uncertainty together, using a distributional preference learning objective instead of BT.

\section{Methodology}
\label{sec:methodology}
The SIMPLE Score is a reference-free metric that evaluates a candidate simplification by jointly predicting its quality and the confidence of that prediction. Specifically, given a complex source sentence $o$ and a candidate simplification $s$, SIMPLE produces \textit{i)} a scalar quality score $\mu(o, s) \in (-1, 1)$, reflecting how well $s$ simplifies $o$ according to human preference, and \textit{ii)} an uncertainty estimate $\sigma$, reflecting the model's confidence in that prediction. The quality score $\mu$ is defined on an interpretable scale, where $+1$ denotes a maximally successful simplification, $0$ a verbatim copy of the source, and $-1$ an adversarial or semantically unrelated sentence. To predict the score, SIMPLE relies on a DeBERTa-v3 cross-encoder (\S\ref{sec:architecture}) trained with two complementary objectives: a distributional preference learning objective that learns to rank alternative simplifications according to human preferences (\S\ref{sec:thurstone}), and a regression objective that calibrates the predicted score against absolute human quality judgments (\S\ref{sec:calibration}). 

\begin{table*}[t]
\centering
\footnotesize
\begin{tabular}{lcccl}
\toprule
\textbf{Metric} & \textbf{Reference} & \textbf{Learned} & \textbf{Source} & \textbf{Primary evaluation focus} \\
\midrule
BLEU \citep{papineni-etal-2002-bleu} & \cmark & \xmark & \xmark & n-gram overlap \\
iBLEU \citep{sun-zhou-2012-joint} & \cmark & \xmark & \cmark & n-gram overlap + copy penalty \\
SARI \citep{xu-etal-2016-optimizing} & \cmark & \xmark & \cmark & Keep / Add / Delete operations \\
BERTScore \citep{zhang2019bertscore} & \cmark & \cmark & \xmark & Contextual semantic similarity \\
LENS \citep{maddela-etal-2023-lens} & \cmark & \cmark & \cmark & Human-rated simplification quality  \\
$\Delta$SLE \citep{cripwell-etal-2023-simplicity} & \xmark & \cmark & \cmark & Predicted simplicity (reading) level \\
LENS-SALSA \citep{heineman-etal-2023-dancing} & \xmark & \cmark & \cmark & Word- and sentence-level edit quality \\
SAMSA \citep{sulem-etal-2018-semantic} & \xmark & \xmark & \cmark & Semantic structure preservation \\
Word-length & \xmark & \xmark & \cmark & Proxy of sentence complexity \\
Sentence-length & \xmark & \xmark & \cmark &  Proxy of sentence complexity  \\
FKGL \citep{kincaid1975derivation} & \xmark & \xmark & \cmark & Readability  \\
FRE \citep{flesch1948new} & \xmark & \xmark & \cmark & Readability  \\
\bottomrule
\end{tabular}
\caption{Baseline metrics used in our experiments, characterized according to 
three dimensions. 
}
\label{tab:baseline}
\end{table*}

\subsection{Architecture}\label{sec:architecture}

\simple is built on DeBERTa-v3 \citep{he2021debertav3} as a
cross-encoder. The source and candidate are concatenated as
$\texttt{[CLS]}\ o\ \texttt{[SEP]}\ s\ \texttt{[SEP]}$,
so that the \texttt{[CLS]} representation encodes cross-attention between source and candidate before being projected into a score. 
Two linear heads produce a \emph{distributional} score from the
\texttt{[CLS]} token representation $\mathbf{h}$:
\begin{align}
  \mu    &= \tanh\!\left( W_\mu\, \mathbf{h} \right) \in (-1, 1), \\
  \sigma &= \operatorname{softplus}\!\left( W_\sigma\, \mathbf{h} \right) + \epsilon > 0,
\end{align}
where $\mu$ is the predicted quality mean and $\sigma$ its uncertainty.
Both heads are trained jointly (\S\ref{sec:thurstone}--\ref{sec:sigma-confidence}):
at inference time \simple reports $\mu$ as its primary scalar score, so it remains a drop-in replacement for any metric expecting a single value, while $\sigma$ provides a per-instance confidence estimate that we show in Section~\ref{sec:results} is predictive of how strongly \simple agrees with human judgements.

\subsection{Distributional Preference Learning}
\label{sec:thurstone}

We model each simplification score as a latent Gaussian
$\text{score}(o,s) \sim \mathcal{N}(\mu, \sigma^2)$,
following Thurstone's Case~III model \citep{thurstone1927law}.
Under this assumption, the probability that simplification $i$ is preferred over $j$ is:
\begin{equation}
  P(i \succ j)
  = \Phi\!\left( \frac{\mu_i - \mu_j}{\sqrt{\sigma_i^2 + \sigma_j^2}} \right),
\end{equation}
where $\Phi$ is the standard normal cumulative distribution function (CDF).
We train \simple to maximise the log-probability of observed preferences, which yields the preference loss $\mathcal{L}_T = -\log P(\text{pos} \succ \text{neg})$.
When a pair also carries a human rating margin $m > 0$, we subtract $m$ from the numerator before passing it to $\Phi$, so the loss becomes:
\begin{equation}
  \mathcal{L}_T
  = -\log \Phi\!\left( \frac{\mu_{\text{pos}} - \mu_{\text{neg}} - m}
    {\sqrt{\sigma_{\text{pos}}^2 + \sigma_{\text{neg}}^2}} \right).
\label{eq:thurstone}
\end{equation}
Subtracting $m$ from the numerator means the loss reaches zero only when $\mu_{\text{pos}} - \mu_{\text{neg}} \geq m$, directly encouraging score differences to be proportional to human rating differences.
For pairs without an annotated margin, $m = 0$ and the equation reduces to plain negative log-likelihood of the preference.

\subsection{Regression Calibration}\label{sec:calibration}

To align the predicted mean $\mu$ with absolute human quality judgements,
we additionally supervise the model on human-rated (source, simplification)
pairs.
We minimise the negative log-likelihood of $\mathcal{N}(\mu, \sigma^2)$ at
the rating target $y$:
\begin{equation}
  \mathcal{L}_{\text{NLL}} = \frac{1}{2}\log(2\pi\sigma^2)
    + \frac{(y - \mu)^2}{2\sigma^2}.
\label{eq:nll}
\end{equation}
This jointly pulls $\mu$ toward the human rating and teaches $\sigma$ to
reflect actual prediction uncertainty, without requiring explicit uncertainty
labels.
The combined objective\footnote{The final loss objective was evaluated against other options, such as using MSE instead of the NLL loss, or using Bradley-Terry instead of Thurstone, and reported in the ablation study in Appendix \ref{appendix:ablation}.} is:
\begin{equation}
  \mathcal{L} = \mathcal{L}_T + \lambda\,\mathcal{L}_{\text{NLL}}.
\label{eq:combined}
\end{equation}

\subsection{Interpreting \texorpdfstring{$\sigma$}{sigma} as Predictive Confidence}
\label{sec:sigma-confidence}

Both training signals used by \simple shape $\sigma$ in a consistent direction.
First, the NLL term (Equation~\ref{eq:nll}) penalises confident-but-wrong predictions more heavily than uncertain ones: when $\mu$ cannot be brought close to the regression target $y$, for instance because the (source, candidate) pair is genuinely ambiguous, the loss is minimised by inflating $\sigma$ to absorb the residual $(y-\mu)^2$, rather than by forcing $\mu$ toward an inconsistent value.
Second, the Thurstone pairwise loss (Equation~\ref{eq:thurstone}) divides the score difference $\mu_i - \mu_j$ by $\sqrt{\sigma_i^2+\sigma_j^2}$: for genuine near-ties, the loss is reduced by increasing $\sigma_i$ and/or $\sigma_j$, softening the implied preference probability $\Phi(\cdot)$ toward $0.5$, rather than by pushing $\mu_i$ and $\mu_j$ apart in an unsupported way.
Both mechanisms therefore associate large $\sigma$ with inputs the model cannot score confidently, and small $\sigma$ with inputs it can score reliably, mirroring the role of predictive variance as an aleatoric confidence signal in heteroscedastic regression and probabilistic reward modelling (see \S\ref{sec:relwork})\footnote{We empirically validate this interpretation in Section~\ref{sec:sigma-validation}.}.

\section{Experimental Settings}
\label{sec:experimental}

\subsection{Backbones}\label{sec:train-det}

We train three variants of \simple using DeBERTa-v3-small, -base, and -large\footnote{Available on HuggingFace with the handles: \texttt{microsoft/deberta-v3-small}, \texttt{microsoft/deberta-v3-base}, \texttt{microsoft/deberta-v3-large}} as the cross-encoder backbone, referred to as \simple-small, \simple-base, and \simple-large, respectively. In-depth training details for each of the models are reported in Appendix \ref{appendix:training-details}.

\subsection{Training Data}
\label{subsec:training_data}

To support the two training objectives introduced in \S\ref{sec:methodology}, we constructed two training sets. The first is designed for pairwise ranking, and it's built by triplets composed of an original sentence and two candidate simplifications. 
The second supports regression calibration and relies on absolute human 
ratings augmented with adversarial examples.


\noindent\textbf{Pairwise ranking supervision.} \noindent Our preference supervision combines direct human judgments with automatically constructed preferences. We construct preference triplets by exploiting dataset structure and heuristic assumptions, including the degree of simplification in professionally written alternatives\footnote{The effect of using these automatically constructed preferences on the overall human judgment correlation was tested in Appendix \ref{appendix:ablation}}. The final training dataset consists of 507,940 preference triplets we built from four different resources: Newsela \citep{xu-etal-2015-problems}, which provides expert-written simplifications of newspaper articles organised across multiple reading levels, ASSET \citep{alva-manchego-etal-2020-asset}, which contains multiple crowdsourced simplifications of the same source sentence derived from Wikipedia\footnote{We exclude the $296$ ASSET source sentences that also occur in our evaluation benchmarks, to avoid any overlap between training and evaluation data.}, OneStopEnglish \citep{vajjala-lucic-2018-onestopenglish}, which provides professionally rewritten versions of the same learning texts at three reading levels (Advanced, Intermediate, Elementary) for L2 learners of English, and SimpEval PAST \citep{maddela-etal-2023-lens}, which contains multiple system-generated simplifications annotated with human quality judgments. From them, we derived four types of preference triplets, each encoding a different type of preference relation: (i) \textbf{Original-simplification triplets}, 
built as two triplets, $(o,s,o)$ and $(s,s,o)$, in which the simplified sentence $s$ is preferred over the original sentence $o$.
(ii) \textbf{Inter-simplification triplets} that are constructed with the original sentence and two possible simplification candidates, where the preferred version is the one that, according to the design of the underlying dataset, has been simplified to a higher degree.
(iii) \textbf{Human-preference triplets} are constructed from SimpEval PAST, where we have the original, two system-generated simplifications from the same source sentence, and human judgments for each simplification. We give the preference to the simplification with a higher human-judged simplicity score, and we use the difference in judgements between the simplifications $m$ as the preference margin in Equation \ref{eq:thurstone}.
(iv) \textbf{Random-sentence triplets} where we have the original sentence, its simplification, and a randomly selected other simplification, and the preference is given to the correct simplification. These triplets should teach the model that preserving the original meaning is a necessary property of simplification.

\noindent\textbf{Regression supervision.} It includes 2,400 human-rated simplifications from SimpEval PAST (100 sources $\times$ 24 system-generated simplifications), whose mean crowd ratings are mapped to the $(-1,1)$ interval using $y = 2r/100 - 1$. Since these ratings provide only limited coverage of the negative half of the score scale, we augmented the training data with synthetic adversarial examples, for a total of 29,573 additional examples covering different types of degenerate transformations: verbatim copies ($y=0$), flipped pairs ($y=-t$ for $t>0.1$), cross-source random text ($y=-1$), word-shuffled ($y=-0.8$), word-dropout ($y=-0.5$), truncation ($y=-0.4$), and 5,000 extra copy anchors from the training corpus. These negative targets are heuristic rather than human-calibrated, as a human-validated resource that provides this kind of judgment, to the best of our knowledge, doesn't exist.

\begin{table*}[t]
\centering
\footnotesize
\begin{tabular}{lccccc}
\toprule
 & \multicolumn{2}{c}{\textbf{Pairwise ranking}} & \multicolumn{2}{c}{\textbf{Correlations}} & \\
\cmidrule(lr){2-3} \cmidrule(lr){4-5}
\textbf{System} & \textbf{Acc} $\uparrow$ & $\boldsymbol{\tau}_\text{all}$ $\uparrow$ & \textbf{Pearson} $\uparrow$ & \textbf{Spearman} $\uparrow$ & \textbf{Beat-rate} $\uparrow$ \\
\midrule
\multicolumn{6}{l}{\textit{Reference-based baselines}} \\
\quad BLEU      & 0.296 & $-$0.409 & $-$0.236 & $-$0.251 & 0.732 \\
\quad SARI      & 0.599 & $+$0.198 & $+$0.330 & $+$0.246 & 0.872 \\
\quad BERTScore & 0.448 & $-$0.103 & $+$0.031$^{*}$ & $+$0.046$^{*}$ & 0.835 \\
\quad iBLEU     & 0.347 & $-$0.306 & $-$0.172 & $-$0.196 & 0.742 \\
\quad LENS      & 0.707 & $+$0.413 & $+$0.319 & $+$0.334 & 0.956 \\
\midrule
\multicolumn{6}{l}{\textit{Reference-free baselines}} \\
\quad SAMSA      & 0.444 & $-$0.112 & $-$0.172 & $-$0.110 & 0.656 \\
\quad Word length & 0.566 & $+$0.132 & $+$0.144 & $+$0.159 & 0.556 \\
\quad Sent. length & 0.614 & $+$0.227 & $+$0.220 & $+$0.194 & 0.393 \\
\quad FKGL         & 0.703 & $+$0.405 & $+$0.274 & $+$0.265 & 0.658 \\
\quad FRE       & 0.686 & $+$0.372 & $+$0.235 & $+$0.244 & 0.638 \\
\quad $\Delta$SLE & 0.758 & $+$0.434 & $+$0.333 & $+$0.352 & 0.691 \\
\quad LENS-SALSA & 0.748 & $+$0.456 & $+$0.379 & $+$0.373 & 0.947 \\
\midrule
\multicolumn{6}{l}{\textit{This work}} \\
\quad \simple-small  & 0.738 & $+$0.475 & \underline{$+$0.414} & $+$0.407 & \textbf{0.994} \\
\quad \simple-base   & \underline{0.781} & \underline{$+$0.562} & \textbf{$+$0.427} & \underline{$+$0.448} & \underline{0.989} \\
\quad \simple-large  & \textbf{0.814} & \textbf{$+$0.628} & $+$0.391 & \textbf{$+$0.454} & \underline{0.989} \\
\bottomrule
\end{tabular}
\caption{%
  Pairwise preference accuracy and Kendall's $\tau_\text{all}$, together with sentence-level Pearson and Spearman correlation with human ratings, on SimpEval 2022.
  We also report the adversarial beat-rate: the fraction of genuine simplifications scored above their adversarial counterpart, averaged over five adversarial types (copy, truncation, shuffle, random replacement, over-deletion) as defined in \ref{sec:evaluation}.
  \textbf{Bold}: best result per column; \underline{underline}: second-best result per column; $^{*}p > 0.05$ (not statistically significant).
}
\label{tab:simpeval2022}
\end{table*}

\subsection{Baseline metrics}
\label{sec:baselines}
We compare the SIMPLE Score against a representative set of automatic evaluation metrics, summarized in Table \ref{tab:baseline}. Following the categorization introduced in \S\ref{sec:relwork}, the selected baselines are representative of the main categories. Among the reference-based baselines, we include the hand-crafted metrics BLEU, iBLEU, SARI, and BERTScore, the latter computed as the F1 similarity between the candidate simplification and the reference following \citet{Li_Shardlow_2024}. We also 
consider LENS, a reference-based learned metric trained on human quality ratings. 
Among the reference-free metrics, we consider the learned approaches $\Delta$SLE, used in its simplicity-gain formulation as the difference between the predicted reading levels of the candidate and the source sentence, and LENS-SALSA, which evaluates edit quality from the source and candidate alone, together with the non-learned metric SAMSA. We additionally include four readability and complexity proxies frequently adopted as proxies of simplification quality \citep{alva-manchego-etal-2025-findings}. Each metric is expressed as a gain between the source sentence $o$ and the candidate simplification $s$, so that positive values indicate an easier candidate. They include: \textit{word-length} measured in characters ($\overline\ell(o)-\overline\ell(s)$), \textit{sentence-length} measured in tokens  ($|o|-|s|$), \textit{FKGL} measured as the proportional reduction in Flesch-Kincaid Grade Level ($\frac{(\text{FKGL}(o)-\text{FKGL}(s))}{\max(|\text{FKGL}(o)|,1)}$) and \textit{FRE} measured as the increase in Flesch Reading Ease ($\text{FRE}(s)-\text{FRE}(o)$). 

\subsection{Evaluation perspectives and benchmarks}
\label{sec:evaluation}

We evaluated \simple and the baseline metrics from five complementary perspectives, each capturing a different aspect 
of simplification. To do so, we relied on evaluation benchmarks that provide the appropriate data. All benchmark data were fully held out from the training of \simple\footnote{For the reference-based metrics, we used all human-written references available for each benchmark, excluding any candidate that coincides with one of its own references.}.

\noindent \textbf{Agreement with human judgments} is evaluated in two ways: (i) we assess whether a metric ranks alternative simplifications of the same source sentence consistently with human preferences. 
We use SimpEval 2022 \citep{maddela-etal-2023-lens} (484 pairwise comparisons) and report pairwise accuracy as the proportion of correctly ranked pairs among all available comparisons\footnote{We also report Kendall's $\tau$ to facilitate comparison with previous work such as \citet{maddela-etal-2023-lens}.}. (ii) We measure the Pearson correlation between metric scores and 
pointwise human judgments on SimpEval 2022.

\noindent \textbf{Analysis of the captured simplicity dimensions} is performed using Simplicity-DA (\citet{10.1162/coli_a_00418}, 600 human-rated $o,s$ pairs) and Structural Simplicity (\citet{sulem-etal-2018-simple}, 1,750 human-rated $o,s$ pairs). Together, the two benchmarks provide human ratings for fluency, grammaticality, meaning preservation, simplicity, and structural simplicity. We report Pearson correlation between metric scores and the corresponding human ratings for each dimension.


\noindent \textbf{Score distribution interpretability} is evaluated by analysing the score distributions produced by each metric 
across three scenarios: (i) genuine simplifications, (ii) complexifications (obtained by swapping the roles of the original sentence and the candidate simplification), and (iii) degenerate simplifications generated from the 360 SimpEval 2022 source sentences by: copying the original text (verbatim copy of $o$), truncation (only 50\% of $o$ is kept), word shuffle ($o$ words are randomly reordered), random replacement (replacing $o$ with an unrelated source sentence of the benchmark), and over-deletion (only 35\% of the words longer than three characters are kept). 
For the degenerate transformations we additionally report the \textit{adversarial beat rate}, i.e. the percentage of times a metric assigns a higher score to the genuine simplification than to its degenerate counterpart.\\
\noindent \textbf{$\sigma$ as a confidence signal}. A core pillar of the \simple Score is that it provides a signal of its own uncertainty in each prediction. To test this, we analyse the calibration of $\sigma$ and whether lower uncertainty corresponds to higher agreement with human judgments.\\
\noindent \textbf{Out-of-domain generalization} is evaluated on Med-EASi \citep{basu2023med}, a dataset of 1,893 expert-to-layman medical simplification pairs from a domain absent from \simple's training data. Unlike the previous benchmarks, Med-EASi provides no human judgments, only pairs of expert and simplified sentences. We therefore test \simple and the other reference-free metrics directionally: whether they can score the genuine simplification pair ($o = $ expert, $s = $ lay) higher then the reversed pair. We also test their adversarial robustness (as in the define above) transfers to this unseen domain.

\section{Results}
\label{sec:results}

\subsection{Agreement with Human Judgments}
\label{subsec:agreement}
In Table~\ref{tab:simpeval2022} we can see the results of the evaluation on pairwise ranking and correlation. By training directly on human preferences, \simple systems are the ones that more closely mimic humans in ranking. In particular, \simple-large is the best-performing system overall.
By looking instead at direct correlation with human judgement, 
\textbf{\simple systems achieve both the highest ranking correlation} with \simple-large ($+0.454$) and the highest Pearson correlation with \simple-base ($+0.427$). Among the other metrics, LENS-SALSA is the best-performing one, achieving a Pearson correlation that is near the worst-performing \simple ($+0.379$). SARI remains competitive with learned metrics on Pearson, while similarity metrics (BLEU, iBLEU and BERTscore) correlate negatively with human judgments. $\Delta$SLE and the other readability-based metrics show overall little correlation with human judgments. 
Among \simple systems, -base seems to be the better calibrated one as it achieves both high Pearson and Spearman. -large instead seems to capture ranking much more strongly, but trades it off with a loss on Pearson\footnote{Examples of simplifications scored with \simple and the baselines can be found in Appendix \ref{appendix:qualitative}}.

\subsection{Analysis of the captured simplicity dimensions}
\label{sec:metaeval}

\begin{table*}[t]
\centering
\footnotesize
\begin{tabular}{lcccccccc}
\toprule
 & \multicolumn{3}{c}{\textbf{Simplicity-DA} (0--100)}
 & \phantom{x}
 & \multicolumn{4}{c}{\textbf{Structural Simplicity} (1--5)} \\
\cmidrule(lr){2-4} \cmidrule(lr){6-9}
\textbf{System}
  & \textbf{Flu.} $\uparrow$
  & \textbf{Mng.} $\uparrow$
  & \textbf{Simp.} $\uparrow$
  &
  & \textbf{Gram.} $\uparrow$
  & \textbf{Mng.} $\uparrow$
  & \textbf{Simp.} $\uparrow$
  & \textbf{Struct.} $\uparrow$ \\
\midrule
\multicolumn{9}{l}{\textit{Reference-based baselines}} \\
\quad BLEU        & .478 & \underline{.653} & .456 && .415 & \underline{.796} & $-$.363 & $-$.365 \\
\quad SARI         & .379 & .599 & .341 && .011$^{*}$ & .406 & $-$.252 & $-$.301 \\
\quad BERTScore    & .610 & \textbf{.764} & .534 && \underline{.495} & \textbf{.830} & $-$.306 & $-$.325 \\
\quad iBLEU        & .482 & .650 & .470 && .413 & .783 & $-$.341 & $-$.345 \\
\quad LENS\textsuperscript{$\dagger$} & --- & --- & --- && --- & --- & --- & --- \\
\midrule
\multicolumn{9}{l}{\textit{Reference-free baselines}} \\
\quad SAMSA        & .106 & .148 & .056$^{*}$ && .183 & .460 & $-$.321 & $-$.284 \\
\quad $\Delta$SLE  & $-$.111 & $-$.311 & $-$.011$^{*}$ && $-$.205 & $-$.680 & \underline{.595} & \underline{.577} \\
\quad LENS-SALSA  & \underline{.657} & .567 & .573 && \textbf{.678} & .403 & .198 & .170 \\
\quad Word length  & $-$.013\textsuperscript{*}  & $-$.084  & $-$.016\textsuperscript{*}  && $-$.232 & .214 & $-$.432 & $-$.456 \\
\quad Sent. length gain & $-$.182 & $-$.380 & $-$.038$^{*}$ && $-$.007$^{*}$ & $-$.621 & \textbf{.679} & \textbf{.726} \\
\quad FKGL             & $-$.147 & $-$.251 & $-$.033$^{*}$ && $-$.292 & $-$.562 & .412 & .407 \\
\quad FRE              & $-$.070$^{*}$ & $-$.116 & .012$^{*}$ && $-$.251 & $-$.475 & .298 & .261 \\
\midrule
\multicolumn{9}{l}{\textit{This work}} \\
\quad \simple-small & .576 & .501 & .606 && .296 & $-$.142 & .537 & .467 \\
\quad \simple-base  & .624 & .584 & \underline{.680} && .439 & .009$^{*}$ & .483 & .396 \\
\quad \simple-large & \textbf{.665} & .588 & \textbf{.695} && .374 & $-$.069 & .531 & .461 \\
\bottomrule
\end{tabular}
\caption{%
  Pearson correlation with human quality ratings on Simplicity-DA and Structural Simplicity.
  %
  %
  \textsuperscript{$\dagger$}LENS requires reference simplifications that are not distributed with this dataset. \textbf{Bold}: best per column; \underline{underline}: second-best; $^{*}p > 0.05$ (not statistically significant).
}
\label{tab:metaeval}    
\end{table*}

Table~\ref{tab:metaeval} shows what aspects of simplification each metric captures and what they miss. We can see that the similarity-based metrics track \textbf{meaning}: BERTScore attains the highest meaning correlation on both benchmarks ($.764$/$.830$) yet turns \emph{negative} on structural simplicity ($-.306$/$-.325$), rewarding content preservation over rewriting. BLEU and iBLEU behave similarly, rewarding the conservation of the content of the original sentence. The length and readability proxies capture the opposite axis: sentence-length gain is the single best predictor of \textbf{structural simplicity} ($.726$), confirming this dimension is largely a length effect, but it collapses on meaning ($-.621$), as does $\Delta$SLE ($-.680$) which is trained to predict Newsela reading levels in isolation from meaning and so carries no meaning preservation signal. FKGL and FRE follow the same trade-off more moderately (structural simplicity $.407$/$.261$; meaning $-.562$/$-.475$), confirming that readability formulas broadly capture a length-correlated notion of simplicity at a smaller, but still substantial, meaning cost. LENS-SALSA instead tracks well-formedness, leading \textbf{grammaticality} ($.678$) and fluency while barely registering structural simplicity ($.198$/$.170$). This is consistent with its fine-tuning on SALSA's word-level edit-quality annotations, which reward local correctness over sentence-level restructuring. \textbf{\simple is the only metric aligned with simplicity itself}: it obtains the best fluency ($.665$) and simplicity ($.695$) correlations on Simplicity-DA and stays positive on the structural-benchmark simplicity dimensions ($.531$/$.461$) where the similarity metrics are negative. Thus, \textbf{\simple captures a simplicity signal comparable to sentence-length gain ($.531$ vs.\ $.679$), while retaining a much stronger association with meaning preservation ($-.069$ vs.\ $-.621$)}.

\begin{figure}[t]
\centering
{\def\svgwidth{\columnwidth}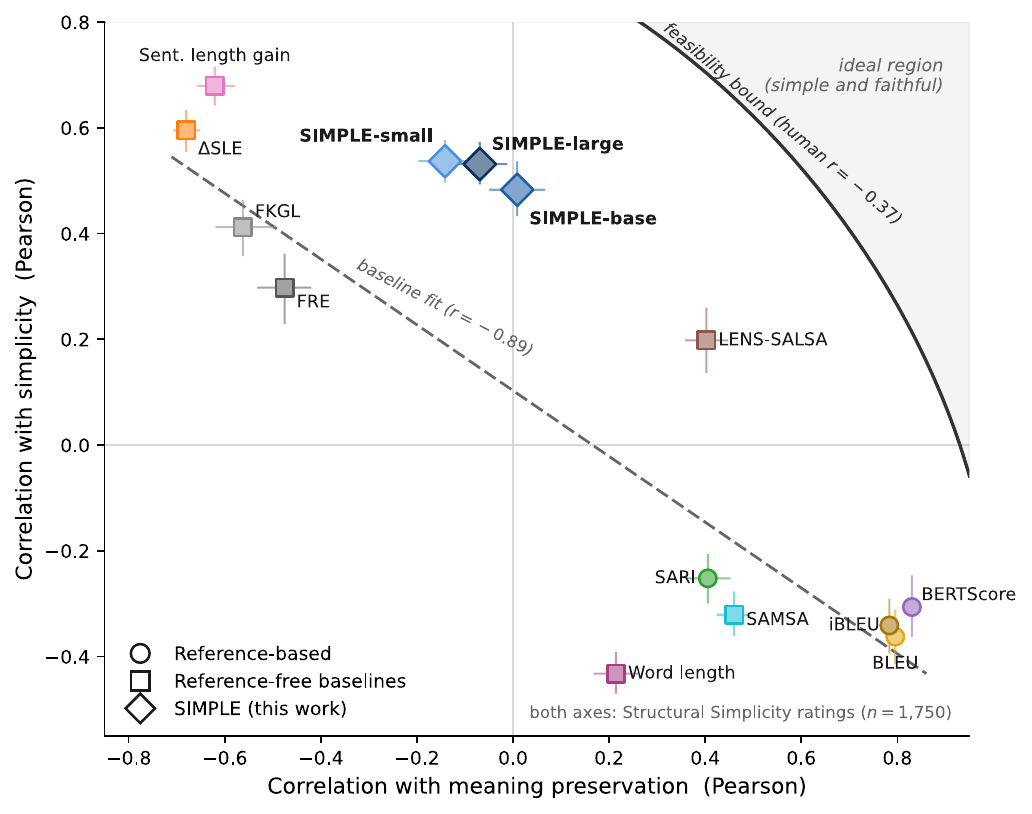}
\caption{Meaning--simplicity trade-off on Structural Simplicity ($n=1{,}750$). Each metric is placed at its Pearson correlation with human meaning preservation
($x$) and simplicity ($y$); bars are bootstrap $95\%$ CIs. The dashed line is the empirical OLS fit to the eleven baselines only ($r=-0.89$).
The solid curve is the \emph{feasibility bound} implied by the human annotators' meaning--simplicity correlation $\rho=-0.37$: ($b_{\max}(a)=\rho a+\sqrt{(1-\rho^2)(1-a^2)}$).}
\label{fig:meaning-simplicity-tradeoff}
\end{figure}

Figure~\ref{fig:meaning-simplicity-tradeoff} jointly plots each metric's correlations with human meaning preservation and simplicity on Structural Simplicity. The eleven baselines exhibit a strong negative association between these correlations ($r=-0.89$). SIMPLE-large lies above their empirical frontier, combining a simplicity correlation of $+0.531$ with a near-neutral meaning correlation ($-0.069$). LENS-SALSA also lies above the frontier, but favours meaning preservation over simplicity. This trade-off is also reflected in the human annotations: meaning preservation and simplicity are negatively correlated on Structural Simplicity ($r=-0.367$), but strongly positively correlated on Simplicity-DA ($r=+0.744$). This relationship constrains how strongly a metric can correlate with both dimensions simultaneously, as illustrated by the feasibility bound in Figure~\ref{fig:meaning-simplicity-tradeoff}. This goes to show that the negative correlation between the SIMPLE Score and meaning on this dataset isn't a failure of adequacy, but rather follows the anti-correlation between simplicity and meaning preservation encoded in this benchmark's annotations.

\begin{table*}[t]
\centering
\footnotesize
\begin{tabular}{lcccc}
\toprule
 & \multicolumn{3}{c}{\textbf{Pairwise ranking accuracy} $\uparrow$} & \\
\cmidrule(lr){2-4}
\textbf{Metric} & \textbf{Expansion} & \textbf{Subst./Del.} & \textbf{Overall} & \textbf{Beat-rate} $\uparrow$ \\
\midrule
\quad \simple-large  & 0.536 & \textbf{0.876} & \textbf{0.796} & \textbf{0.897} \\
\quad FKGL           & 0.466 & 0.761 & 0.692 & 0.473 \\
\quad FRE            & \underline{0.610} & 0.739 & 0.709 & 0.521 \\
\quad Word length    & \textbf{0.662} & 0.635 & 0.641 & 0.551 \\
\quad Sent. length   & 0.081 & 0.614 & 0.489 & 0.322 \\
\quad SAMSA$^\dagger$ & 0.454 & 0.246 & 0.313 & 0.405 \\
\quad $\Delta$SLE    & 0.554 & \underline{0.840} & \underline{0.773} & 0.515 \\
\quad LENS-SALSA    & 0.520 & 0.738 & 0.687 & \underline{0.852} \\
\bottomrule
\end{tabular}
\caption{Pairwise ranking accuracy on Med-EASi. These are stratified by simplification edit type: ``Expansion'' pairs ($n=444$) are insertion/elaboration-dominant; ``Subst./Del.'' pairs ($n=1{,}449$) are replacement/deletion-dominant or length-preserving.
\textbf{Bold}: best result per column; \underline{underline}: second-best result per column.}
\label{tab:medeasi-pairwise-ranking}
\end{table*}

\subsection{Score Distribution Interpretability}
\label{sec:score-distributions}
\begin{table}[t]
\scriptsize
\setlength{\tabcolsep}{4.5pt}
\begin{tabular}{l ccc c}
\toprule
\textbf{Metric} & \textbf{Genuine} & \textbf{Complex.} & \textbf{Adversarial} & \textbf{Beat-rate} $\uparrow$ \\
\midrule
\multicolumn{5}{l}{\textit{Reference-based baselines}} \\
\quad BLEU      & $+$.30\,(.17) & $+$.43\,(.17) & $+$.17\,(.19) & .732 \\
\quad SARI      & $+$.42\,(.10) & $+$.52\,(.14) & $+$.28\,(.07) & .872 \\
\quad BERTScore & $+$.94\,(.02) & $+$.95\,(.02) & $+$.88\,(.05) & .835 \\
\quad iBLEU     & $+$.23\,(.14) & $+$.35\,(.16) & $+$.13\,(.14) & .742 \\
\quad LENS      & $+$.65\,(.13) & $+$.38\,(.10) & $+$.20\,(.21) & .956 \\
\midrule
\multicolumn{5}{l}{\textit{Reference-free baselines}} \\
\quad SAMSA         & $+$.24\,(.14) & $+$.19\,(.14) & $+$.16\,(.16) & .656 \\
\quad Word length\textsuperscript{$\dagger$}   & --- & --- & --- & .556 \\
\quad Sent.\ length\textsuperscript{$\dagger$} & --- & --- & --- & .393 \\
\quad FKGL\textsuperscript{*}          & --- & --- & --- & .658 \\
\quad FRE\textsuperscript{$\dagger$}           & --- & --- & --- & .638 \\
\quad $\Delta$SLE   & $+$.25\,(.19) & $-$.25\,(.19) & $+$.13\,(.18) & .691 \\
\quad LENS-SALSA    & $+$.72\,(.08) & $+$.61\,(.06) & $+$.20\,(.47) & .947 \\
\midrule
\multicolumn{5}{l}{\textit{This work}} \\
\quad \simple-small & $+$.58\,(.21) & $-$.64\,(.20) & $-$.56\,(.35) & \textbf{.994} \\
\quad \simple-base  & $+$.64\,(.26) & $-$.67\,(.20) & $-$.54\,(.36) & \underline{.989} \\
\quad \simple-large & $+$.66\,(.25) & $-$.68\,(.19) & $-$.56\,(.34) & .989 \\
\bottomrule
\end{tabular}
\caption{Score distribution summary on the SimpEval 2022 pointwise set: mean\,(std.\ dev.) alongside the adversarial beat-rate. Metrics marked \textsuperscript{$\dagger$} are unbounded statistics, so we omit their distribution values. Due to FKGL\textsuperscript{*} normalization, its columns aren't comparable to each other, so we omit the metric.}
\label{tab:distribution-beatrate}
\end{table}

A core feature of the \simple Score is that its score is bounded on an interpretable scale $[-1,+1]$, where $[-1,0]$ is reserved for verbatim copies, complexifications, and degenerate rewrites, and $(0,+1]$ for genuine simplifications. Table~\ref{tab:distribution-beatrate} summarises the three distribution scenarios (see Section \ref{sec:evaluation}) and the adversarial beat-rate for every metric.
\simple is the only metric that discriminates correctly in \emph{all three} scenarios. On genuine simplifications, its mean sits well into the positive half of the scale (\simple-large mean $=+.66$), giving meaningful within-set discrimination; on complexifications its mean turns negative (mean $=-.68$); and on adversarial candidates its mean is also negative (mean $=-.56$). 
This is reflected in the adversarial \emph{beat-rate} 
on which \simple is the most robust metric, led by \simple-small at $0.994$. This is largely due to its training set construction: unlike the baselines, \simple is trained to avoid these adversarial pitfalls (we show how this behavior transfers to out-of-domain medical texts in Section \ref{sec:medeasi}).  
By providing an interpretable score scale that reliably distinguishes genuine simplifications from degenerate rewrites, \textbf{\simple is well suited not only for evaluating TS systems but also for supporting human revision of simplified texts.} 
The other learned metrics each fail in at least one scenario, and their beat rates fall accordingly. LENS and LENS-SALSA discriminate well among genuine simplifications but remain strictly positive on both complexifications (mean $=+.38$ and $+.61$) and adversarial (mean $=+.20$ for both). $\Delta$SLE is the closest competitor on complexification, correctly turning negative on average (mean $=-.25$), but fails on adversarial, where its mean ($+.13$) sits close to its genuine mean ($+.25$), giving it the lowest beat-rate of the learned metrics ($0.691$). 
BERTScore is saturated near its ceiling in every scenario and separates none of them; SARI and BLEU shift \emph{upward} on complexifications, rewarding the deletions that reversal introduces; SAMSA is essentially flat across all three\footnote{Full per-metric statistics, and the in-depth discussion are in Appendix~\ref{sec:appendinx_sigma}.}. 

\subsection{\texorpdfstring{$\sigma$}{sigma} as a Confidence Signal}
\label{sec:sigma-validation}

As hypothesized in Section~\ref{sec:sigma-confidence}, \simple's predicted uncertainty behaves as a reliable per-instance confidence estimate: low for reliably evaluated simplifications and high for ambiguous ones. 
On the SimpEval 2022 pointwise set ($n = 360$), predicted uncertainties range from $0.05$ to $0.42$ (median $0.051$), with 96\% of examples concentrated in the interval $[0.05, 0.10]$ and a small high-uncertainty tail. The strongest evidence in favor of $\sigma$ being a good confidence estimate comes from pairwise ranking. Sorting the 484 evaluation pairs by confidence, ranking accuracy increases monotonically from $0.636$ in the least-confident quartile to $0.810$, $0.901$, and $0.909$ across the remaining quartiles (overall accuracy = $0.814$). \\
In other words, {\bf \simple scores that have lower $\sigma$ are 
more likely to agree with human preferences}.
For pointwise quality prediction, the relationship is weaker but still apparent at the extremes. Across the full dataset, the predicted score $\mu$ reaches Pearson $r = 0.391$ (Spearman $\rho = 0.454$; Table~\ref{tab:simpeval2022}). Restricting evaluation to the lowest-$\sigma$ 5\% of examples increases correlation to $r = 0.900$ ($\rho = 0.678$), whereas the highest-$\sigma$ 5\% falls to $r = 0.232$ ($\rho = 0.301$), indicating that $\sigma$ still identifies particularly reliable and unreliable predictions.
Finally, we evaluate whether $\sigma$ is calibrated as a probability estimate. Binning the model-implied pairwise confidences yields an expected calibration error of ECE $= 0.095$. Compared against a Monte-Carlo null of a perfectly calibrated model with \simple's own confidence distribution (expected floor ECE $= 0.027$, 95\% interval $[0.014, 0.042]$), we find that raw $\sigma$ is overconfident ($p < 0.001$). A single temperature parameter ($T \approx 1.96$), fitted by five-fold cross-validation, roughly halves the error to ECE $= 0.050$. However, this is sensitive to binning resolution: against a null recomputed for the temperature-scaled confidences, it is indistinguishable from perfect calibration at 8 bins ($[0.018, 0.055]$, $p = 0.058$) but significant at 15 ($p = 0.003$). We therefore conclude that temperature scaling substantially reduces, but does not fully remove, \simple's miscalibration.

\subsection{Out-of-Domain Generalisation: Med-EASi}
\label{sec:medeasi}
Table~\ref{tab:medeasi-pairwise-ranking} reports pairwise ranking accuracy on Med-EASi. 
\simple-large achieves the highest overall accuracy ($0.796$), above $\Delta$SLE ($0.773$) and LENS-SALSA ($0.687$). Performance degrades on expansion-type rewrites, which are simplifications that are longer than their original, for all learned metrics ($0.536$ for \simple-large, $0.554$ for $\Delta$SLE, $0.520$ for LENS-SALSA). This is an edit type largely absent from their training data, as it's rare in simplification datasets. Readability metrics such as FKGL ($0.466$) and Sent.~length ($0.081$) fall to or below chance on the same split, and SAMSA ($0.313$) falls below chance overall. Moreover, \simple's capabilities of correctly ranking genuine simplification above complexification and degenerate simplifications seem to transfer into other domains, reaching a beat-rate of $0.897$. Besides \simple and LENS-SALSA ($0.852$), all the other metrics fall within chance ranking these adversarial candidates. \textbf{Overall, \simple generalises well on unseen textual domains and leads all currently available reference-free metrics}; however, its generalization capabilities seem to be tied to the type of simplification operations that are present in its training signal\footnote{A detailed analysis of \simple's $\sigma$-based self-monitoring behaviour on Med-EASi, including its relationship to directional accuracy and edit type, is in Appendix~\ref{app:appendinx_meadeasi}.}. 

\section{Conclusion}

In this paper, we introduced SIMPLE Score, a reference-free learned evaluation metric that reframes text simplification evaluation as a preference-learning problem rather than predicting an absolute target. Across multiple benchmarks, SIMPLE consistently outperformed existing metrics, showing stronger agreement with human judgments, a better characterization of human perceptions of simplicity, more interpretable score distributions, and robust generalization to an unseen domain. Interestingly, SIMPLE's effectiveness seems to stem primarily from its formulation rather than model scale, with the largest SIMPLE performing just marginally better than the base and small ones. Beyond these empirical findings, we believe this reformulation constitutes the main contribution of our work, as it naturally enables a more practical evaluation framework for real-world simplification scenarios. In realistic settings, where reference simplifications are often unavailable, jointly predicting a quality score and its uncertainty allows users to identify evaluations that require human inspection, while the interpretable score scale naturally flags negative-scoring candidates as unsuccessful simplifications, including likely complexifications, enabling users to prioritize revision efforts.

\section*{Limitations}

Although \simple consistently outperforms existing metrics across the evaluated benchmarks, some limitations should be acknowledged. First, the model is trained on existing simplification datasets and therefore inherits the notion of simplification quality reflected in those resources. Its behavior may differ in domains or user populations with substantially different simplification preferences. Second, our experiments focus exclusively on sentence-level simplification; extending the proposed framework to document-level evaluation remains future work. Third, while SIMPLE predicts an uncertainty estimate together with each quality score, this value reflects a reasonably calibrated model's confidence rather than a direct estimate of evaluation error. Out-of-domain evaluation has been performed; however, we only explored a single domain and only directionally. This is partly due to the fact that simplification resources outside of the news and Wikipedia genre are rare, and, to the best of our knowledge, none report human judgments of simplicity. Finally, although we argue that the proposed formulation is well suited for human-in-the-loop simplification workflows, these practical benefits have not yet been validated through dedicated user studies or deployment in real-world applications.

\section*{Acknowledgements}

This work has been supported by the project TALEVA ``Tool for Advanced LanguagE model eVAluation'' - PR FESR 2021-2027, Azioni 1.1.4.1 e 1.6.2 STEP - Bando 2 ``Progetti di ricerca e sviluppo per le MPMI e Midcap'' - CUP D57H26011370009. 
Partial support was also received by the project “Ordering Data for Efficient Representation Learning” (IsCd8\_ORDER), funded by CINECA under the ISCRA initiative, for the availability of HPC resources and support.



\bibliography{custom}

\appendix

\newpage 

\section{Architecture and Training Data Ablation Study}
\label{appendix:ablation}

Table~\ref{tab:ablation} reports four ablations on DeBERTa-v3-base. All variants share the backbone and the hyperparameters, and differ only in the training objective, the training data, or both.

\begin{table*}[t]
\centering
\scriptsize
\setlength{\tabcolsep}{5pt}
\begin{tabular}{llcccccc}
\toprule
 & & \multicolumn{2}{c}{\textbf{Pairwise ranking}} & \multicolumn{2}{c}{\textbf{Correlations}} & \multicolumn{2}{c}{\textbf{SimpEval 2022} ($n{=}360$)} \\
\cmidrule(lr){3-4} \cmidrule(lr){5-6} \cmidrule(lr){7-8}
\textbf{Objective} & \textbf{Training data} & \textbf{Acc} $\uparrow$ & $\boldsymbol{\tau}_\text{all}$ $\uparrow$ & \textbf{Pearson} $\uparrow$ & \textbf{Spearman} $\uparrow$ & \textbf{Distr.} mean\,(std.) & \textbf{Beat-rate} $\uparrow$ \\
\midrule
\multicolumn{8}{l}{\textbf{Pairwise ranking data vs.\ regression data}} \\
\quad NLL only       & regression & 0.669 & $+$0.339 & 0.235 & 0.225 & $+$.29\,(.22) & 0.962 \\
\quad Thurstone only & pairwise   & \textbf{0.781} & \textbf{$+$0.562} & \textbf{0.416} & \textbf{0.433} & $+$.81\,(.35) & \textbf{0.974} \\
\midrule
\multicolumn{8}{l}{\textbf{Pairwise loss ablations}} \\
\quad BT + MSE        & full & 0.707 & $+$0.413 & 0.282 & 0.356 & $+$.91\,(.34) & 0.982 \\
\quad BT + NLL        & full & 0.700 & $+$0.401 & 0.293 & 0.287 & $+$.79\,(.28) & 0.988 \\
\quad Thurstone + MSE & full & \textbf{0.781} & \textbf{$+$0.562} & 0.380 & 0.437 & $+$.86\,(.25) & \textbf{0.991} \\
\quad Thurstone + NLL (\simple-base) & full & \textbf{0.781} & \textbf{$+$0.562} & \textbf{0.427} & \textbf{0.448} & $+$.64\,(.26) & 0.989 \\
\midrule[\heavyrulewidth]
 & & \multicolumn{2}{c}{\textbf{Pairwise ranking}} & \multicolumn{2}{c}{\textbf{Correlations}} & \multicolumn{2}{c}{\textbf{All test examples} ($n{=}460$)} \\
\cmidrule(lr){3-4} \cmidrule(lr){5-6} \cmidrule(lr){7-8}
\textbf{Objective} & \textbf{Training data} & \textbf{Acc} $\uparrow$ & $\boldsymbol{\tau}_\text{all}$ $\uparrow$ & \textbf{Pearson} $\uparrow$ & \textbf{Spearman} $\uparrow$ & \textbf{Distr.} mean\,(std.) & \textbf{Beat-rate} $\uparrow$ \\
\midrule
\multicolumn{8}{l}{\textbf{Thurstone + NLL vs.\ NLL on the same human ratings}} \\
\quad NLL only        & SimpEval PAST    & 0.669 & $+$0.339 & 0.235 & 0.225 & $+$.24\,(.27) & 0.939 \\
\quad Thurstone + NLL & SimpEval PAST & \textbf{0.748} & \textbf{$+$0.496} & \textbf{0.305} & \textbf{0.344} & $+$.60\,(.48) & \textbf{0.959} \\
\midrule
\multicolumn{8}{l}{\textbf{Artificial Preference Pair Ablation}} \\
\quad Thurstone + NLL & SimpEval PAST & 0.748 & $+$0.496 & 0.305 & 0.344 & $+$.60\,(.48) & 0.959 \\
\quad Thurstone + NLL (\simple-base) & full & \textbf{0.781} & \textbf{$+$0.562} & \textbf{0.427} & \textbf{0.448} & $+$.53\,(.37) & \textbf{0.963} \\
\bottomrule
\end{tabular}
\caption{%
  Ablation study on DeBERTa-v3-base, split into the four ablations of Appendix~\ref{appendix:ablation}.
  All variants share the backbone and the hyperparameters.
  \textbf{Training data}: \emph{pairwise} and \emph{regression} are the two training sets of \S\ref{subsec:training_data}, and \emph{full} uses both;
  \emph{SimpEval PAST} keeps only the SimpEval PAST preference triplets and ratings, plus synthetic adversarial examples built from its source sentences.
  \textbf{Acc} and Kendall $\tau_\text{all}$ are on SimpEval 2022 ($n=484$ pairs).
  \textbf{Pearson} and \textbf{Spearman} are sentence-level correlations on SimpEval 2022 ($n=360$).
  \textbf{Distr.} is the mean\,(std.) of the scores of genuine simplifications, in \simple's native $(-1,{+}1)$ range.
  \textbf{Beat-rate} is the adversarial beat-rate averaged over the five adversarial types (\S\ref{sec:evaluation}).
  Distr.\ and beat-rate are computed on SimpEval 2022 ($n=360$) in the upper half, as in Table~\ref{tab:simpeval2022}, and on all 460 test examples (SimpEval 2022 and ASSET) in the lower half, the set on which they are available for the SimpEval PAST model.
  \textbf{Bold}: best result within each ablation.
}
\label{tab:ablation}
\end{table*}

\subsection{Pairwise Ranking Data vs.\ Regression Data}
\label{appendix:ablation-isolation}
We first train each objective in isolation, on the data it is designed for: NLL only on the regression set (the SimpEval PAST ratings and the synthetic adversarial examples), and Thurstone only on the pairwise ranking set (\S\ref{subsec:training_data}).
Thurstone only is better on every measure: pairwise accuracy $0.781$ vs $0.669$, $\tau_\text{all}$ $0.562$ vs $0.339$, Pearson $0.416$ vs $0.235$, Spearman $0.433$ vs $0.225$, and beat-rate $0.974$ vs $0.962$.
It already reaches the pairwise accuracy of the full model ($0.781$): the pairwise ranking data and objective do most of the discriminative work, and the regression signal alone cannot replace preference ranking.

\subsection{Pairwise Loss Ablations}
\label{appendix:ablation-losses}
We then fix the training data to the full training set and compare four combinations of preference learning loss (Bradley--Terry or Thurstone) and regression loss (MSE or NLL).
\textbf{Thurstone's model is the primary driver of discriminative performance.}
Replacing Bradley--Terry with Thurstone raises pairwise accuracy from $0.707$ to $0.781$ with MSE and from $0.700$ to $0.781$ with NLL, and Pearson from $0.282$ to $0.380$ and from $0.293$ to $0.427$, while changing the regression loss moves pairwise accuracy by at most $0.007$. However, \textbf{the regression signal's parameterisation matters too: NLL helps, MSE can hurt.}
With Thurstone, MSE and NLL give the same pairwise accuracy, but NLL gives the best Pearson ($0.427$) and Spearman ($0.448$) of the four combinations, whereas MSE even lowers Pearson with respect to Thurstone only ($0.416\rightarrow0.380$).
This suggests it is specifically the NLL objective, and not the presence of any regression term, that helps calibrate $\mu$ against absolute human ratings.
The NLL parameterisation is also necessary for the uncertainty estimate $\sigma$ to function as a confidence signal (\S\ref{sec:sigma-validation}): without the NLL term, $\sigma$ receives no gradient from prediction residuals and cannot track when $\mu$ is unreliable.

\subsection{Thurstone + NLL vs.\ NLL on the Same Human Ratings}
\label{appendix:ablation-matched}
Part of the advantage of our formulation could come from the additional data it unlocks: the pairwise objective can learn from preferences, while a regression objective needs absolute ratings.
To separate the two, we compare the objectives on the same human annotations.
The SimpEval PAST ratings are the only absolute human ratings in our training data, and the only human labels the NLL-only model sees.
We therefore train Thurstone + NLL on SimpEval PAST only: its human-preference triplets, which are derived from the same ratings, the ratings themselves, and synthetic adversarial examples built from its 100 source sentences.
Thurstone + NLL obtains higher pairwise accuracy ($0.748$ vs $0.669$), $\tau_\text{all}$ ($0.496$ vs $0.339$), Pearson ($0.305$ vs $0.235$), Spearman ($0.344$ vs $0.225$), and beat-rate ($0.959$ vs $0.939$).
On the same human supervision, combining the preference learning loss with a regression loss has an advantage over absolute-target regression: its gains do not come only from the additional data it unlocks, but from the formulation itself.

\subsection{Artificial Preference Pairs Ablation}
\label{appendix:ablation-data}
Most of our preference triplets do not come from human judgments: we derive them from the structure of Newsela, ASSET, and OneStopEnglish, for example by selecting as the preferred sentence of a pair the one written with a lower target reading level (\S\ref{subsec:training_data}).
To test whether these artificial preferences improve agreement with human judgments, we compare \simple-base trained on SimpEval PAST only (Appendix~\ref{appendix:ablation-matched}) with \simple-base trained on the full training set.
Adding the artificial preferences improves every agreement measure: pairwise accuracy rises from $0.748$ to $0.781$, $\tau_\text{all}$ from $0.496$ to $0.562$, Pearson from $0.305$ to $0.427$, and Spearman from $0.344$ to $0.448$, while adversarial robustness is nearly unchanged (beat-rate $0.959$ vs $0.963$).

\section{Training Details}
\label{appendix:training-details}
All models are optimised with AdamW \citep{loshchilov-hutter-2019-decoupled} with a linear warmup over 6\% of steps and gradient clipping at 1.0. We use a learning rate of $2 \times 10^{-5}$ for \simple-small and $10^{-5}$ for \simple-base and \simple-large, a batch size of 32, 16, and 8, respectively, and train for 5 epochs. \simple-large uses gradient checkpointing to reduce memory. The regression weight is $\lambda = 0.7$ (Equation~\ref{eq:combined}).
The checkpoint with the highest inter-simplification pairwise accuracy on the held-out validation set is selected.

\section{Score Distribution Analysis}
\label{sec:appendinx_sigma}

\begin{figure*}[t]
\centering
{\def\svgwidth{\textwidth}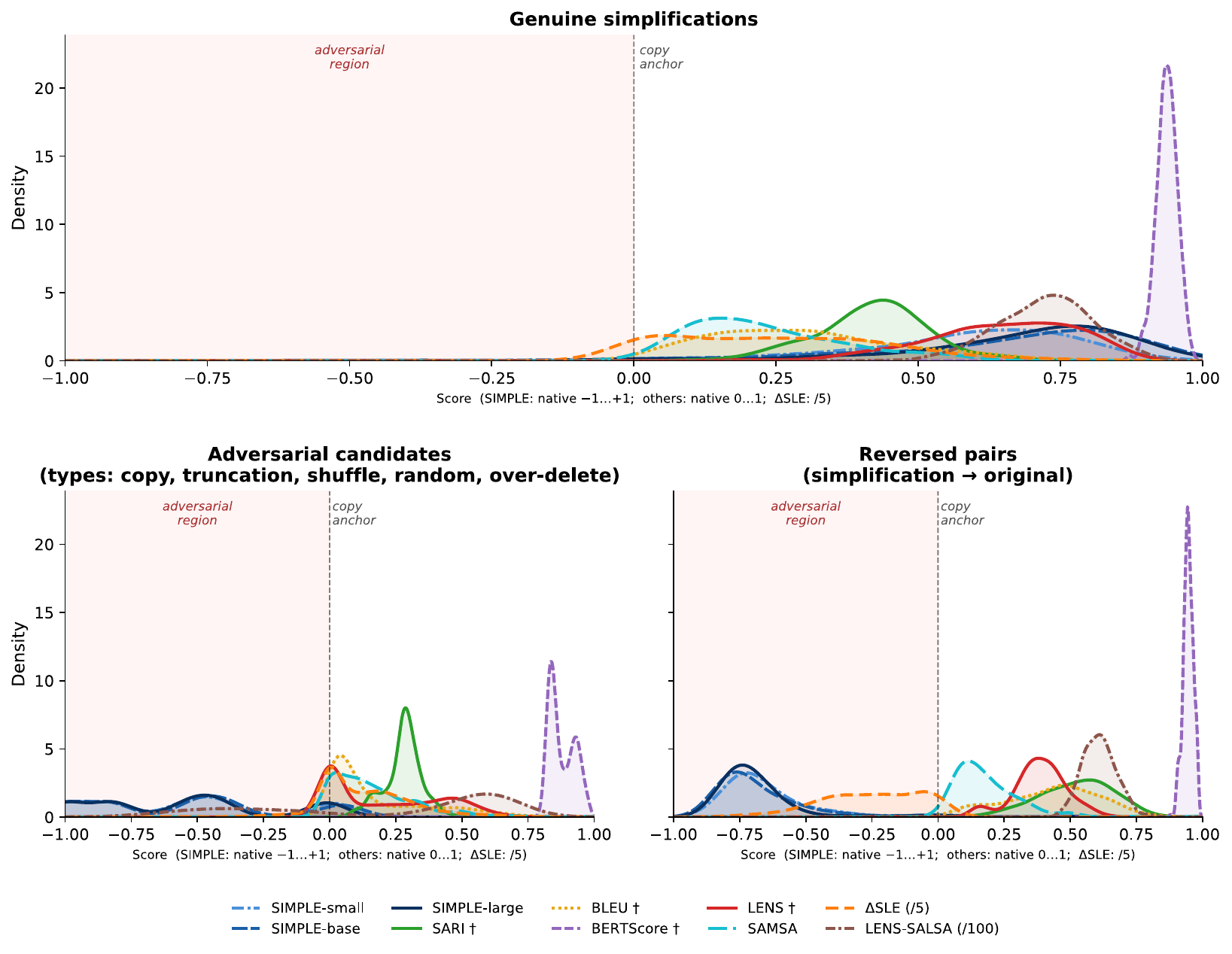}
\caption{%
  Score distributions on the SimpEval 2022 pointwise test set ($n=360$), estimated via kernel density. Top: genuine simplifications. Bottom left: adversarial candidates (five types: copy, truncation, shuffle, random replacement,  over-deletion). Bottom right: \emph{reversed} pairs, in which the genuine
  simplification is used as the source and the original (complex) sentence as the candidate---a complexification that a good reference-free metric
  should penalise. All three panels share the same $y$-axis (density) scale. \simple is shown in its native $(-1,{+}1)$ range to preserve the semantic anchors: $0$ marks a verbatim copy of the source and $-1$ marks a
  semantically unrelated string; all other metrics are shown in their native $[0,1]$ range.
  $\Delta$SLE is divided by 5 (the Newsela reading-level scale range) and LENS-SALSA by 100 (its native $0$--$100$ quality scale) to bring them into $[-1,{+}1]$.
  Metrics marked \textsuperscript{$\dagger$} require reference gold simplifications at inference time.
}
\label{fig:score-distributions}
\end{figure*}

\begin{table*}[t]
\centering
\footnotesize
\setlength{\tabcolsep}{4.5pt}
\begin{tabular}{l cccc cccc cccc}
\toprule
 & \multicolumn{4}{c}{\textbf{Genuine}} & \multicolumn{4}{c}{\textbf{Adversarial}} & \multicolumn{4}{c}{\textbf{Reversed}} \\
\cmidrule(lr){2-5}\cmidrule(lr){6-9}\cmidrule(lr){10-13}
\textbf{Metric} & mean & std & $p_{10}$ & $p_{90}$ & mean & std & $p_{10}$ & $p_{90}$ & mean & std & $p_{10}$ & $p_{90}$ \\
\midrule
\multicolumn{13}{l}{\textit{This work}} \\
\quad \simple-small & $+$.58 & .21 & $+$.29 & $+$.79 & $-$.56 & .35 & $-$1.00 & $+$.01 & $-$.64 & .20 & $-$.80 & $-$.42 \\
\quad \simple-base  & $+$.64 & .26 & $+$.30 & $+$.88 & $-$.54 & .36 & $-$1.00 & $+$.05 & $-$.67 & .20 & $-$.82 & $-$.45 \\
\quad \simple-large & $+$.66 & .25 & $+$.36 & $+$.86 & $-$.56 & .34 & $-$1.00 & $-$.01 & $-$.68 & .19 & $-$.81 & $-$.56 \\
\midrule
\multicolumn{13}{l}{\textit{Learned baselines}} \\
\quad LENS\textsuperscript{$\dagger$} & $+$.65 & .13 & $+$.46 & $+$.81 & $+$.20 & .21 & $+$.00 & $+$.51 & $+$.38 & .10 & $+$.27 & $+$.51 \\
\quad LENS-SALSA & $+$.72 & .08 & $+$.62 & $+$.83 & $+$.20 & .47 & $-$.51 & $+$.66 & $+$.61 & .06 & $+$.53 & $+$.69 \\
\quad $\Delta$SLE & $+$.25 & .19 & $+$.01 & $+$.50 & $+$.13 & .18 & $-$.00 & $+$.35 & $-$.25 & .19 & $-$.50 & $-$.01 \\
\midrule
\multicolumn{13}{l}{\textit{Other baselines}} \\
\quad SARI\textsuperscript{$\dagger$} & $+$.42 & .10 & $+$.28 & $+$.53 & $+$.28 & .07 & $+$.17 & $+$.36 & $+$.52 & .14 & $+$.34 & $+$.70 \\
\quad BERTScore\textsuperscript{$\dagger$} & $+$.94 & .02 & $+$.91 & $+$.96 & $+$.88 & .05 & $+$.82 & $+$.95 & $+$.95 & .02 & $+$.93 & $+$.97 \\
\quad BLEU\textsuperscript{$\dagger$} & $+$.30 & .17 & $+$.10 & $+$.55 & $+$.17 & .19 & $+$.01 & $+$.49 & $+$.43 & .17 & $+$.16 & $+$.65 \\
\quad SAMSA & $+$.24 & .14 & $+$.08 & $+$.44 & $+$.16 & .16 & $+$.00 & $+$.38 & $+$.19 & .14 & $+$.07 & $+$.33 \\
\bottomrule
\end{tabular}
\caption{Per-metric score-distribution statistics (mean, standard deviation, 10th and 90th percentiles) across the three scenarios of Figure~\ref{fig:score-distributions}, computed on SimpEval 2022 only: genuine simplifications ($n=360$), adversarial candidates (five types pooled, $n=1{,}800$), and reversed/complexification pairs ($n=360$). \simple is in its native $(-1,{+}1)$ range; other metrics in their native $[0,1]$ range, except $\Delta$SLE ($/5$) and LENS-SALSA ($/100$), rescaled as in Figure~\ref{fig:score-distributions}. Only \simple places its genuine mass in the positive half and its adversarial and reversed mass in the negative half. Metrics marked \textsuperscript{$\dagger$} require reference simplifications at inference time.}
\label{tab:score-dist-stats}
\end{table*}

This appendix expands the summary in Section~\ref{sec:score-distributions}. Table~\ref{tab:score-dist-stats} reports, for every metric and every scenario, the mean, standard deviation, and $10$th/$90$th percentiles of the score distributions plotted in Figure~\ref{fig:score-distributions}. We discuss each scenario in turn.

\paragraph{Genuine simplifications.} \simple-large distributes scores across the positive half of $(-1,1)$ (median $=0.74$, $p_{10}=0.36$, $p_{90}=0.86$), reflecting meaningful within-set discrimination. BERTScore instead compresses into a narrow ceiling band ($p_{10}=0.91$, $p_{90}=0.96$) with less than five points of effective dynamic range. LENS ($p_{10}=0.46$, $p_{90}=0.81$), LENS-SALSA ($p_{10}=0.62$, $p_{90}=0.83$), SARI, and $\Delta$SLE spread more widely but remain strictly positive across all instances, so a positive score alone carries no absolute meaning for these metrics.

\paragraph{Complexification.} \simple-large assigns a negative score to $98.1\%$ of reversed pairs (median $={-}0.72$), cleanly separating complexification from genuine simplification. $\Delta$SLE correctly assigns negative scores to $94.7\%$ of reversed pairs (median $={-}0.24$), the second-best directional detector. Every other metric stays positive: BERTScore's reversed distribution (mean $=0.95$) is indistinguishable from its genuine one (mean $=0.94$), since it measures semantic similarity regardless of rewrite direction; SARI and BLEU shift \emph{upward} (mean $=0.52$ and $0.43$ vs.\ $0.42$ and $0.30$ on genuine), inadvertently rewarding the deletions that reversal introduces; LENS decreases to mean $=0.38$ but stays strictly positive; and LENS-SALSA barely moves (mean $=0.61$ vs.\ $0.72$), giving no indication that the direction has been inverted.

\begin{table}[t]
\centering
\small
\setlength{\tabcolsep}{4pt}
\begin{tabular}{l ccccc}
\toprule
\textbf{Metric} & \textbf{Copy} & \textbf{Trunc.} & \textbf{Shuf.} & \textbf{Rand.} & \textbf{O-del.} \\
\midrule
\multicolumn{6}{l}{\textit{This work}} \\
\quad \simple-small & $+$.01 & $-$.42 & $-$.83 & $-$1.00 & $-$.55 \\
\quad \simple-base  & $+$.02 & $-$.39 & $-$.83 & $-$1.00 & $-$.51 \\
\quad \simple-large & $-$.01 & $-$.42 & $-$.82 & $-$1.00 & $-$.54 \\
\midrule
\multicolumn{6}{l}{\textit{Learned baselines}} \\
\quad LENS\textsuperscript{$\dagger$} & $+$.48 & $+$.18 & $+$.00 & $+$.35 & $+$.00 \\
\quad LENS-SALSA & $+$.60 & $+$.51 & $-$.49 & $+$.60 & $-$.19 \\
\quad $\Delta$SLE & $+$.00 & $+$.22 & $+$.08 & $+$.07 & $+$.28 \\
\midrule
\multicolumn{6}{l}{\textit{Other baselines}} \\
\quad SARI\textsuperscript{$\dagger$} & $+$.17 & $+$.33 & $+$.28 & $+$.28 & $+$.32 \\
\quad BERTScore\textsuperscript{$\dagger$} & $+$.95 & $+$.91 & $+$.85 & $+$.83 & $+$.85 \\
\quad BLEU\textsuperscript{$\dagger$} & $+$.43 & $+$.27 & $+$.05 & $+$.02 & $+$.09 \\
\quad SAMSA & $+$.26 & $+$.15 & $+$.32 & $+$.00 & $+$.09 \\
\bottomrule
\end{tabular}
\caption{Mean score assigned to each adversarial subtype (copy, truncation, shuffle, random replacement, over-deletion), per metric, on the SimpEval 2022 pointwise test set ($n=360$ per type). \simple is the only metric that scores copies near its $0$ copy-anchor and drives every genuine degradation negative, reaching $-1.00$ on random replacement. Scaling matches Table~\ref{tab:score-dist-stats}. Metrics marked \textsuperscript{$\dagger$} require reference simplifications.}
\label{tab:adv-subtypes}
\end{table}

\paragraph{Adversarial candidates.} Table~\ref{tab:adv-subtypes} breaks the pooled adversarial scores down by subtype. \simple's semantic anchors ($0=$ verbatim copy, $-1=$ semantically unrelated) provide a natural, calibration-free mapping: copies score near $0$ (\simple-large mean $={-}0.01$), word-shuffled candidates at $-0.82$, and random replacements at $-1.00$, without any dedicated adversarial objective. $\Delta$SLE scores copies and random replacements near zero (means $0.00$ and $0.07$) but reads length reduction as simplification, assigning positive scores to truncations (mean $=0.22$) and over-deletions (mean $=0.28$)---explaining its lower beat-rates on those types ($0.547$ and $0.436$). LENS scores verbatim copies at mean $=0.48$ and random replacements at $0.35$, both overlapping with the lower tail of its genuine distribution (mean $=0.65$, $p_{10}=0.46$). BLEU rewards verbatim copies above genuine simplifications (mean $=0.43$ vs.\ $0.30$), since the source shares n-gram content with its reference simplifications. BERTScore assigns random replacements a mean of $0.83$, only $0.11$ below genuine ($0.94$), failing to distinguish unrelated text from a successful rewrite. LENS-SALSA, whose word-level tagging is sensitive to fluency, sharply penalises word-shuffled candidates (mean $={-}0.49$) and over-deletions (mean $={-}0.19$) but scores verbatim copies (mean $=0.60$) and random replacements (mean $=0.60$) close to its genuine mean ($0.72$), since both remain fluent: it flags disfluent degradations while missing meaning-level ones such as copying and topic substitution.

\section{Kendall's $\tau_b$ on Simplicity-DA and Structural Simplicity}

\begin{table*}[t]
\centering
\small
\begin{tabular}{lcccccccc}
\toprule
 & \multicolumn{3}{c}{\textbf{Simplicity-DA} (0--100)}
 & \phantom{x}
 & \multicolumn{4}{c}{\textbf{Structural Simplicity} (1--5)} \\
\cmidrule(lr){2-4} \cmidrule(lr){6-9}
\textbf{System}
  & \textbf{Flu.} $\uparrow$
  & \textbf{Mng.} $\uparrow$
  & \textbf{Simp.} $\uparrow$
  &
  & \textbf{Gram.} $\uparrow$
  & \textbf{Mng.} $\uparrow$
  & \textbf{Simp.} $\uparrow$
  & \textbf{Struct.} $\uparrow$ \\
\midrule
\multicolumn{9}{l}{\textit{Reference-based baselines}} \\
\quad BLEU        & \phantom{$-$}.294 & \underline{.444} & \phantom{$-$}.304 && \phantom{$-$}.329 & \phantom{$-$}\underline{.617} & $-$.199 & $-$.177 \\
\quad SARI         & \phantom{$-$}.201 & \phantom{$-$}.399 & \phantom{$-$}.207 && $-$.029$^{*}$ & \phantom{$-$}.217 & $-$.145 & $-$.186 \\
\quad BERTScore    & \phantom{$-$}.400 & \textbf{.586} & \phantom{$-$}.376 && \phantom{$-$}\underline{.387} & \textbf{\phantom{$-$}.667} & $-$.169 & $-$.160 \\
\quad iBLEU        & \phantom{$-$}.301 & \phantom{$-$}.441 & \phantom{$-$}.319 && \phantom{$-$}.325 & \phantom{$-$}.601 & $-$.182 & $-$.162 \\
\quad LENS\textsuperscript{$\dagger$} & --- & --- & --- && --- & --- & --- & --- \\
\midrule
\multicolumn{9}{l}{\textit{Reference-free baselines}} \\
\quad SAMSA        & \phantom{$-$}.073 & \phantom{$-$}.126 & \phantom{$-$}.048$^{*}$ && \phantom{$-$}.131 & \phantom{$-$}.369 & $-$.245 & $-$.206 \\
\quad $\Delta$SLE  & $-$.066 & $-$.206 & \phantom{$-$}.017$^{*}$ && $-$.177 & $-$.494 & \phantom{$-$}.386 & \phantom{$-$}\underline{.350} \\
\quad LENS-SALSA  & \textbf{\phantom{$-$}.499} & \phantom{$-$}.404 & \phantom{$-$}\underline{.493} && \textbf{\phantom{$-$}.474} & \phantom{$-$}.246 & \phantom{$-$}.215 & \phantom{$-$}.201 \\
\quad Word length  & $-$.045\textsuperscript{*}  & $-$.029\textsuperscript{*}  & $-$.007\textsuperscript{*}  && $-$.158 & \phantom{$-$}.163 & $-$.321 & $-$.349 \\
\quad Sent. length gain & $-$.051$^{*}$ & $-$.237 & \phantom{$-$}.009$^{*}$ && \phantom{$-$}.005$^{*}$ & $-$.457 & \textbf{\phantom{$-$}.486} & \textbf{\phantom{$-$}.530} \\
\quad FKGL             & $-$.088 & $-$.195 & $-$.011$^{*}$ && $-$.269 & $-$.495 & \phantom{$-$}.296 & \phantom{$-$}.274 \\
\quad FRE              & $-$.082 & $-$.106 & $-$.005$^{*}$ && $-$.224 & $-$.398 & \phantom{$-$}.194 & \phantom{$-$}.150 \\
\midrule
\multicolumn{9}{l}{\textit{This work}} \\
\quad \simple-small & \phantom{$-$}.339 & \phantom{$-$}.292 & \phantom{$-$}.427 && \phantom{$-$}.119 & $-$.194 & \phantom{$-$}\underline{.410} & \phantom{$-$}.340 \\
\quad \simple-base  & \phantom{$-$}.392 & \phantom{$-$}.367 & \phantom{$-$}.479 && \phantom{$-$}.291 & \phantom{$-$}.007$^{*}$ & \phantom{$-$}.361 & \phantom{$-$}.281 \\
\quad \simple-large & \phantom{$-$}\underline{.428} & \phantom{$-$}.370 & \textbf{\phantom{$-$}.522} && \phantom{$-$}.189 & $-$.131 & \phantom{$-$}.398 & \phantom{$-$}.327 \\
\bottomrule
\end{tabular}
\caption{%
  Kendall's $\tau_b$ correlation with human quality ratings on Simplicity-DA and Structural Simplicity.
  \textbf{Bold}: best per column; \underline{underline}: second-best; $^{*}p > 0.05$ (not statistically significant).
}
\label{tab:metaeval-kendall}
\end{table*}

Table~\ref{tab:metaeval-kendall} reports Kendall's $\tau_b$ correlation with human quality ratings on Simplicity-DA and Structural Simplicity as a rank-based counterpart to Table~\ref{tab:metaeval} and Section~\ref{sec:metaeval}. We report $\tau_b$ rather than Spearman's $\rho$ because the Structural Simplicity ratings are heavily tied (only $13$ distinct values over $n=1{,}750$): $\tau_b$ excludes tied pairs from its concordant/discordant counts, so a metric is not penalised for ordering candidates (as all metrics generate continuous values for each pair) that annotators instead rated identically.

\section{Out-of-domain generalization of $\sigma$}
\label{app:appendinx_meadeasi}

We further investigate whether SIMPLE's directional discrimination and uncertainty estimation transfer to an unseen domain. We evaluate on Med-EASi \citep{basu2023med}, which contains 1,893 expert-to-layman medical-text simplification pairs drawn from SIMPWIKI and the Merck Manual (MSD). None of these examples occur in SIMPLE's training data. Since Med-EASi provides no human quality ratings, we use the known direction of  simplification (expert~$\rightarrow$~layman) as ground truth. We therefore evaluate directional transfer and $\sigma$-based self-monitoring rather than correlation with human judgments. We report results on the held-out test split ($n=300$) and use the full pooled dataset ($n=1{,}893$) for the operation-type analysis below.

\begin{figure*}[t]
\centering
{\def\svgwidth{\textwidth}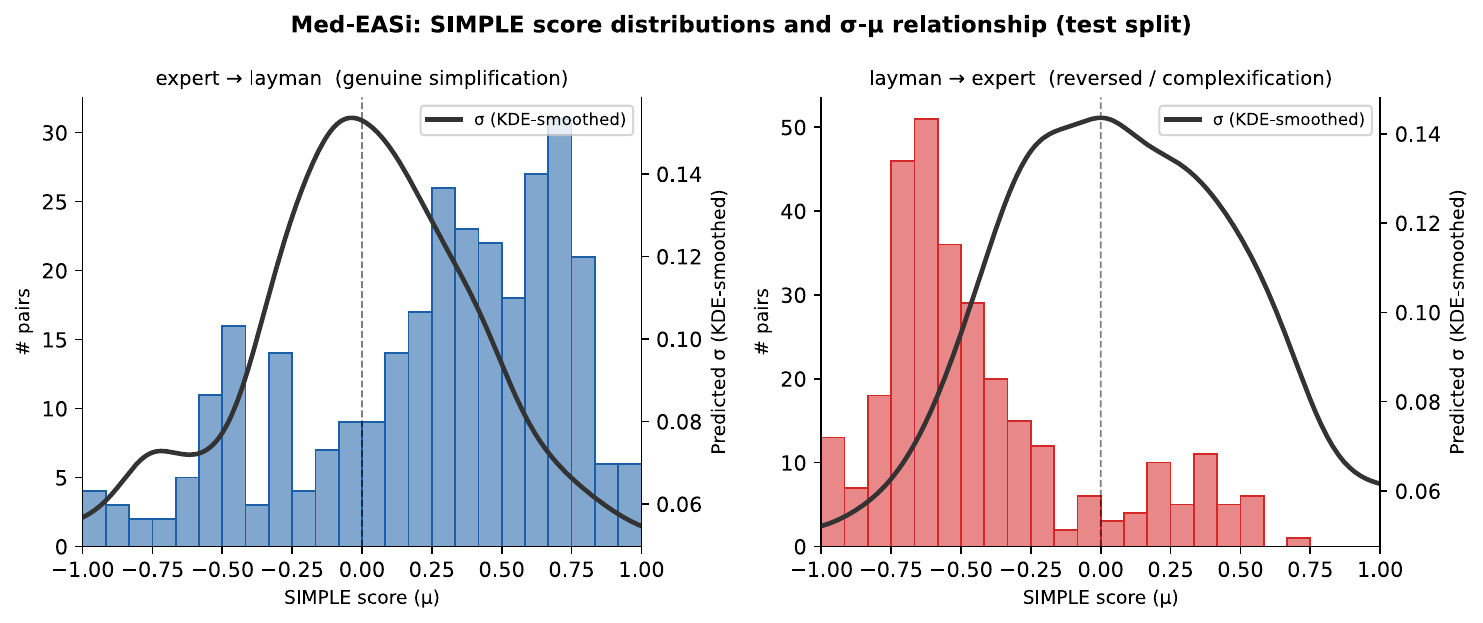}
\caption{%
  Med-EASi (test split, $n=300$): distribution of \simple-large's score $\mu$ on genuine simplification pairs (expert $\rightarrow$ layman, left) and reversed/complexification pairs (layman $\rightarrow$ expert, right), with a Gaussian-kernel-smoothed curve of predicted $\sigma$ as a function of $\mu$ overlaid (right axis). On genuine pairs $\mu$ is positive for $73.3\%$ of examples ($\text{median}=0.341$); on reversed pairs $\mu$ is negative for $85.0\%$ ($\text{median}=-0.546$). In both panels predicted $\sigma$ peaks near the directional decision boundary ($\mu\approx0$) and is lowest where \simple-large is both confident and directionally correct (large positive $\mu$ for genuine pairs; large negative $\mu$ for reversed pairs).
}
\label{fig:medeasi-distributions}
\end{figure*}

\paragraph{Directional transfer and uncertainty.}
Figure~\ref{fig:medeasi-distributions} shows that SIMPLE-large largely preserves its ability to distinguish simplifications from their reversed counterparts despite the domain shift. On the test split, 73.3\% of genuine simplifications receive a positive score (median $\mu=0.341$), while 85.0\%
of reversed pairs receive a negative score (median $\mu=-0.546$). These results indicate that the score retains its directional interpretation on medical text, although performance is lower than the 98\% reversed-negative rate observed in-domain (Section~\ref{sec:appendinx_sigma}).\\
Predicted uncertainty also varies meaningfully across these examples. On the full set of genuine simplification pairs, $\sigma$ is negatively correlated with $\mu$ (Spearman's $\rho=-0.363$, $p=4.5\times10^{-60}$).
Moreover, pairs assigned a negative score ($\mu<0$) have higher median uncertainty than those assigned a non-negative score ($0.080$ vs.\ $0.061$; Mann--Whitney $p=2.8\times10^{-7}$). Thus, uncertainty tends to increase when SIMPLE assigns an incorrect directional judgment.


\paragraph{Effect of simplification operation.}
This relationship is not uniform across edit types. Based on the dataset's edit annotations, we divide the pairs into expansion-type rewrites (insertion/elaboration-dominant, $n=444$, 23.5\%) and substitution/deletion-type rewrites (replacement/deletion-dominant or length-preserving, $n=1{,}449$, 76.5\%).

For substitution/deletion pairs, SIMPLE achieves high directional accuracy, assigning a positive score to 81.7\% of genuine simplifications. Its uncertainty also reliably distinguishes correct from incorrect predictions:
$\sigma$ is negatively correlated with directional correctness
(Spearman's $\rho=-0.485$, $p=1.5\times10^{-86}$), and incorrectly judged pairs have higher median uncertainty than correctly judged ones ($0.095$ vs.\ $0.060$; $p=4.3\times10^{-10}$).

\begin{figure}[t]
\centering
{\def\svgwidth{0.48\textwidth}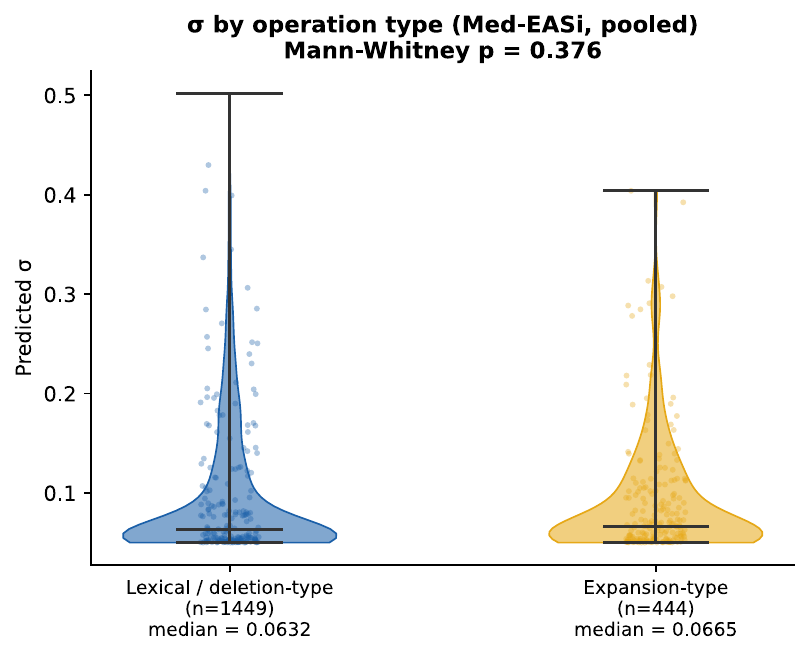}
\caption{Predicted $\sigma$ on Med-EASi genuine pairs (pooled, $n=1{,}893$), split by operation type. The marginal distributions are not significantly different (Mann--Whitney $p=0.376$), but the relationship between $\sigma$ and directional correctness differs sharply between the two groups (see text).}
\label{fig:medeasi-sigma-optype}
\end{figure}

For expansion-type rewrites, however, both signals deteriorate. Only 45.9\% of genuine simplifications receive a positive score, and uncertainty no longer distinguishes correct from incorrect predictions (Spearman's $\rho=+0.050$, $p=0.29$; median $\sigma=0.067$ vs.\ $0.066$, $p=0.84$). Figure~\ref{fig:medeasi-sigma-optype} further shows that the marginal uncertainty distributions do not differ significantly between
the two groups (Mann--Whitney $p=0.376$). This suggests that the
reliability of $\sigma$ depends on the type of simplification operation, rather than simply on the domain of the input text.\\
Expansion and elaboration operations are less represented in SIMPLE's training data, which may explain this limitation. On this unfamiliar operation type, neither the predicted score nor its associated uncertainty provides a reliable indication of simplification quality.

\begin{figure*}[t]
\centering
{\def\svgwidth{\textwidth}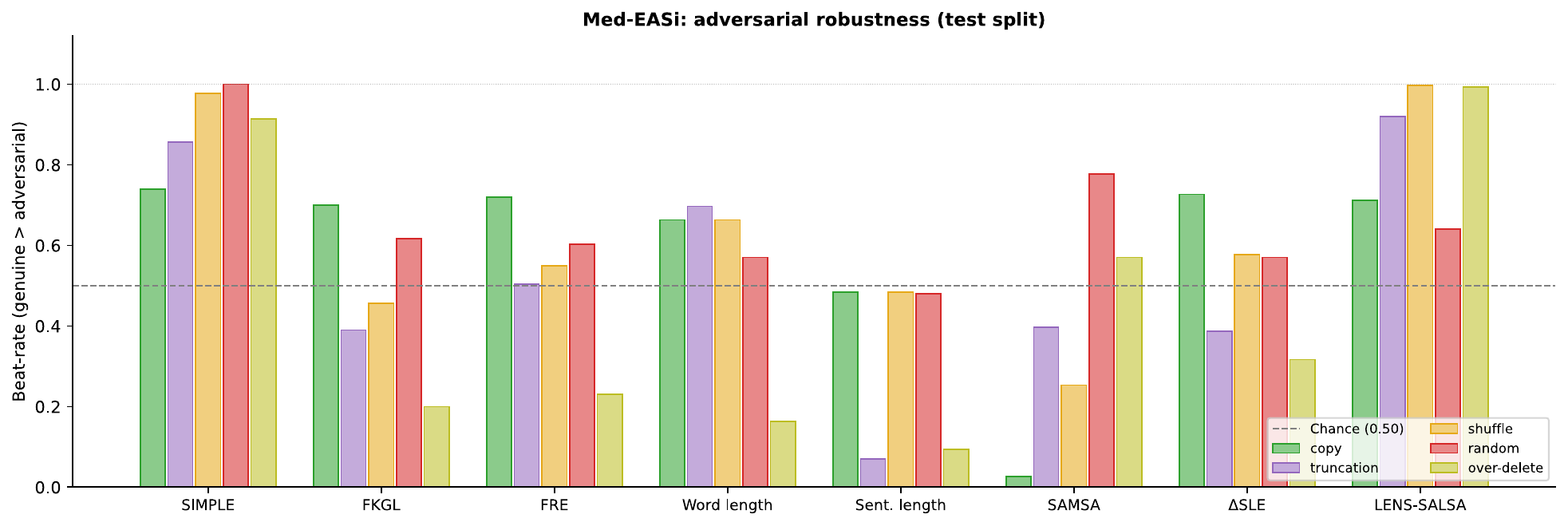}
\caption{Med-EASi (test split, $n=300$): adversarial beat-rate (fraction of pairs where the genuine simplification outscores the adversarial candidate built from the same source) for five adversarial types, per metric. The dashed line marks chance ($0.50$).}
\label{fig:medeasi-adversarial}
\end{figure*}

\paragraph{Adversarial robustness.}
Finally, we investigate whether SIMPLE's ability to identify degenerate
simplifications also transfers to medical text. Figure~\ref{fig:medeasi-adversarial}
reports the adversarial beat-rate for five types of transformations.
SIMPLE-large maintains consistently high performance across all five types, with beat-rates ranging from 0.740 for verbatim copies to 1.000 for random replacements. In contrast, the baselines show substantial variation across transformation types. LENS-SALSA is the strongest reference-free baseline overall (average beat-rate 0.852), but remains vulnerable to meaning-level transformations such as copying (0.712) and
random replacement (0.640). Other metrics exhibit pronounced weaknesses on specific transformations, including SAMSA on copies (0.027), sentence length on truncation (0.070), and FKGL on over-deletion (0.200).\\
Overall, these results show that SIMPLE's ability to identify degenerate transformations transfers to an unseen medical domain. However, its uncertainty estimates are not equally reliable across simplification operations: they remain informative for substitution/deletion rewrites but fail to identify unreliable predictions for expansion-type rewrites.
This qualification highlights the importance of considering both the domain and the type of transformation when interpreting SIMPLE's uncertainty estimates.

\section{Qualitative Examples}
\label{appendix:qualitative}

Table~\ref{tab:qualitative} compares \simple-large with BERTScore, SARI, LENS-SALSA, and the sentence-length and FKGL gains on examples from SimpEval 2022. To make them comparable, all scores other than \simple's, including the human ratings, are expressed on a 0--1 scale.

\paragraph{Genuine simplifications.} On all three simplifications, \simple's score is the closest to the human rating, always within $.06$ of it, while the closest baseline is off by $.07$ to $.09$. Simplification~A, the highest rated, keeps the length of its source: sentence-length gain scores it $.000$, below both lower-rated simplifications, while \simple scores it $+.807$ against a human rating of $.867$.

\paragraph{Copies and degenerate candidates.} \simple scores the verbatim copy at $-.018$, close to the $0$ anchor of its scale; the two gains are $0$ by construction, while BERTScore, SARI and LENS-SALSA give it $.938$, $.178$ and $.524$. On the truncation and on the unrelated sentence, \simple is the only metric with a negative score ($-.425$, and $-1.000$, the bottom of its scale). Sentence-length gain scores the truncation $+.515$, above all three simplifications, and LENS-SALSA scores the unrelated sentence $.678$, as high as Simplifications~B and~C.

\paragraph{Complexification.} The bottom block uses a SimpEval 2022 simplification as the source and its original sentence as the candidate. \simple scores this complexification $-.653$ and is the only metric that goes negative: all five baselines give it a positive score, with BERTScore at $.979$ and SARI at $.708$.

\providecommand{\qualstack}[2]{\begin{tabular}[t]{@{}r@{}}#1\\(#2)\end{tabular}}
\begin{table*}[t]
\centering
\scriptsize
\setlength{\tabcolsep}{4pt}
\renewcommand{\arraystretch}{1.2}
\begin{tabularx}{\textwidth}{@{}>{\raggedright\arraybackslash}Xrrrrrrr@{}}
\toprule
\textbf{Candidate} & \textbf{Human} & \textbf{\simple} & \textbf{BERTScore}$^\dagger$ & \textbf{SARI}$^\dagger$ & \textbf{LENS-SALSA} & \textbf{Sent.\ len.} & \textbf{FKGL} \\
\midrule
\multicolumn{8}{@{}>{\raggedright\arraybackslash}p{\textwidth}@{}}{\textit{Source:} In Marriages and Infidelities, Oates explicitly alludes to novellas and short stories by earlier writers, making use of either their titles or their themes and adapting them in accordance with her artistic intentions.} \\
\addlinespace[2pt]
\textbf{Simplification A:} In Marriages and Infidelities, Oates uses many short stories and novellas by earlier writers. She uses their titles or their themes, and changes them to fit her own ideas of what is important. & .867 & \textbf{\qualstack{$+$.807}{$-$.059}} & \qualstack{.944}{$+$.077} & \qualstack{.550}{$-$.317} & \qualstack{.786}{$-$.080} & \qualstack{.000}{$-$.867} & \qualstack{$+$.467}{$-$.400} \\
\addlinespace[1pt]
\textbf{Simplification B:} In Marriages and Infidelities, Oates hints to novellas and short stories by earlier writers. She uses their titles or their themes and adapts them to fit with her artistic intentions. & .770 & \textbf{\qualstack{$+$.757}{$-$.013}} & \qualstack{.945}{$+$.175} & \qualstack{.397}{$-$.373} & \qualstack{.679}{$-$.091} & \qualstack{$+$.091}{$-$.679} & \qualstack{$+$.503}{$-$.267} \\
\addlinespace[1pt]
\textbf{Simplification C:} In Marriages and Infidelities, Oates references novellas and short stories written by earlier authors, which she adapts to meet her artistic goals. & .747 & \textbf{\qualstack{$+$.776}{$+$.029}} & \qualstack{.940}{$+$.194} & \qualstack{.527}{$-$.220} & \qualstack{.673}{$-$.073} & \qualstack{$+$.333}{$-$.413} & \qualstack{$+$.214}{$-$.533} \\
\addlinespace[1pt]
\textbf{Copy:} \textit{identical to the source} & -- & \textbf{$-$.018} & .938 & .178 & .524 & \textbf{.000} & \textbf{.000} \\
\textbf{Truncation:} In Marriages and Infidelities, Oates explicitly alludes to novellas and short stories by earlier writers, making & -- & \textbf{$-$.425} & .901 & .383 & .423 & $+$.515 & $+$.225 \\
\textbf{Unrelated:} Robinson returned to West Point in 1972 to serve as the 3rd Regimental Tactical officer, where he was tasked with developing and training cadets. & -- & \textbf{$-$1.000} & .835 & .290 & .678 & $+$.273 & $+$.296 \\
\midrule
\multicolumn{8}{@{}>{\raggedright\arraybackslash}p{\textwidth}@{}}{\textit{Source (a SimpEval 2022 simplification):} The movie has so far made over \$552 million worldwide, making it the eighth highest-grossing movie.} \\
\addlinespace[2pt]
\textbf{Complexification:} The film has grossed over \$552 million worldwide, becoming the eighth highest-grossing film of 2022. \textit{(the original sentence)} & -- & \textbf{$-$.653} & .979 & .708 & .586 & $+$.062 & $+$.081 \\
\bottomrule
\end{tabularx}
\caption{Examples from SimpEval 2022 scored by \simple-large and five baselines. All scores other than \simple's are on a 0--1 scale: human ratings and LENS-SALSA are divided by 100, and sentence-length gain is the relative reduction in tokens, $(|o|-|s|)/|o|$. \textbf{Top:} three simplifications of the same source with their human ratings (A and C are system outputs, B is human-written), a verbatim copy of the source, a truncation and an unrelated sentence. \textbf{Bottom:} a complexification, where a SimpEval 2022 simplification is the source and its original sentence is the candidate. For the rated simplifications, the difference from the human rating is shown under each score and the closest score is in bold. In the other rows, bold marks the expected behaviour: a score within .05 of 0 for the copy, a negative score for the truncation and the complexification, and the bottom of the scale ($-1$ for \simple, 0 for the others) for the unrelated sentence. $^\dagger$Reference-based, using the SimpEval 2022 human simplifications as references (excluding the candidate itself).}
\label{tab:qualitative}
\end{table*}

\end{document}